\documentclass{article}

\usepackage[dblblindworkshop, final]{neurips_2026}
\workshoptitle{Towards Test-Time Continual Learning Agents (TTCL)}

\usepackage[utf8]{inputenc} 
\usepackage[T1]{fontenc}    
\usepackage{hyperref}       
\usepackage{url}            
\usepackage{booktabs}       
\usepackage{amsfonts}       
\usepackage{nicefrac}       
\usepackage{microtype}      
\usepackage{xcolor}         
\usepackage{multirow}
\usepackage{amssymb}
\usepackage{graphicx}
\usepackage{colortbl}
\usepackage{tikz}
\usepackage{pifont}
\usepackage{caption}
\usepackage{subcaption}
\usepackage{wrapfig}
\usepackage[most]{tcolorbox}
\usepackage{amsthm}
\usepackage{listings}
\usepackage[linesnumbered,lined,boxed,commentsnumbered]{algorithm2e}

\newtcolorbox{promptbox}[1]{
    colback=gray!3, colframe=gray!45, boxrule=0.5pt, arc=1mm, left=5pt, right=5pt, top=5pt, bottom=5pt, title=\textbf{#1}, fonttitle=\small,
}

\newcommand{\highlightred}[1]{\colorbox{red!20}{#1}}

\newcommand{\highlightgreen}[1]{\colorbox{green!20}{#1}}

\usepackage[most]{tcolorbox}

\usepackage{xcolor}

\definecolor{promptgray}{RGB}{247,247,247}

\definecolor{promptborder}{RGB}{190,190,190}

\title{MEMO: Memory-Guided Error Momentum for Prompt Optimization in Long-Context Reasoning}

\author{%
Hang Li$^{1}$\quad Yichi Zhang$^2$\quad Chenyang Zhu$^2$\quad Anoop Kumar$^2$\quad Daben Liu$^2$\\
$^1$Michigan State University$^1$, Capital One$^2$\\
\texttt{lihang4@msu.edu}
}

\begin{document}

\maketitle

\begin{abstract}
While automatic prompt optimization (APO) provides a powerful framework for test-time learning, extending it to long-context reasoning (LCR) introduces new optimization challenges. The substantially increased context length makes joint reflection over large batches impractical, forcing existing approaches to rely on single-example updates that can introduce substantial optimization noise. To address this challenge, we propose MEMO (\textbf{M}emory-Guided \textbf{E}rror \textbf{Mo}mentum), a framework that accumulates textual feedback from individual reflections through an error-frequency memory unit. MEMO aggregates error signals across iterations and incorporates them into subsequent reflections as prior knowledge, enabling single-example reflections to capture recurring error patterns without jointly processing multiple long-context samples. In addition, MEMO tracks error frequencies and suppresses stochastic noise by triggering prompt updates only when recurring errors exceed a predefined frequency threshold. Together, these designs resemble momentum in gradient-based optimization by leveraging accumulated historical signals to suppress sample-specific noise, enabling more effective and context-efficient optimization. Experiments on the LCR benchmark Oolong demonstrate that MEMO consistently outperforms existing APO methods across different backbone models, yielding average improvements ranging from 1\% to 4\%. Ablation studies and case analyses further validate the effectiveness of MEMO’s key components.
\end{abstract}

\section{Introduction}
\label{sec:intro}
Using self-evolving methods to improve the test-time performance of LLM agents has become increasingly popular in recent studies~\cite{tao2024survey,wu2025evolver}. These methods enable deployed models to continuously adapt to new issues encountered in complex real-world scenarios~\cite{yan2026openskill}. Among them, automatic prompt or context optimization (APO) has demonstrated both effectiveness and cost efficiency compared with traditional fine-tuning-based approaches~\cite{agrawal2026gepa}, making it particularly valuable for state-of-the-art closed-source models where parameter-level fine-tuning is often infeasible. 

In general, existing APO methods follow an iterative optimization pipeline. The process first uses a task-execution model to generate predictions for a given task using an initial prompt. It then collects reflections from an external reflection model on incorrectly solved examples and, finally, refines the existing prompt into a new version that incorporates the identified error patterns and helps avoid similar errors in future generations~\cite{pryzant2023automatic}. Overall, prompt optimization has often been interpreted as performing textual stochastic gradient descent (TSGD)~\cite{yuksekgonul2025optimizing}, where the prompt serves as the model parameter in textual space, while reflections generated from error cases act as textual gradients that guide subsequent optimization.

\begin{wrapfigure}{r}{0.485\columnwidth}
    \centering
    \vspace{-2mm}
    \includegraphics[width=\linewidth]{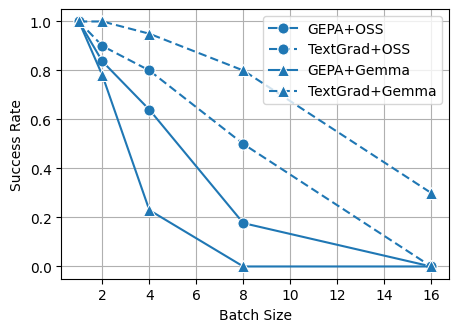}
    \caption{Success rate under different batch sizes.}
    \label{fig:batch_success}
    \vspace{-2mm}
\end{wrapfigure}

While recent APO studies have demonstrated promising results on conventional tasks with relatively short contexts, their application to emerging long-context reasoning problems (LCR)~\cite{liu2025comprehensive} introduces new challenges due to the substantially increased input length. Specifically, these methods typically perform joint reflection over multiple error samples to identify shared error patterns and reduce optimization noise caused by sample-specific or inaccurate reflections, a mechanism called \emph{joint reflection}. However, for LCR tasks, concatenating multiple long-context examples can easily exceed the model’s maximum context length, causing joint reflection to fail. As illustrated in Fig.~\ref{fig:batch_success}, the success rate of reflection decreases substantially as the batch size increases for existing methods. However, restricting reflection to a few samples generates noisy, localized signals that reduce optimization efficiency and overall performance under limited budgets. 

To address these challenges, we draw inspiration from momentum-based optimization, which accumulates historical signals to reduce optimization noise~\cite{sutskever2013importance}. Although MAPO~\cite{cui2024introducing} has explored momentum in APO, it still relies on joint reflection and incorporates momentum primarily through historical prompt modifications during refinement. Consequently, it provides limited support for aggregating generalizable error signals when reflection is restricted to only a few or a single example. Motivated by this limitation, we propose \textbf{MEMO} (\textbf{M}emory-Guided \textbf{E}rror \textbf{Mo}mentum), which introduces momentum directly into the reflection process through an error-frequency memory unit. MEMO accumulates error modes across individual reflections and uses them as prior knowledge in subsequent iterations, allowing recurring patterns to emerge without jointly processing multiple long-context examples. A frequency-based triggering mechanism further filters isolated or noisy errors by refining the prompt only when errors recur sufficiently often, while time-based pruning removes outdated error modes. Together, these designs enable stable and context-efficient APO under the single-example reflection constraint of LCR tasks. To demonstrate the effectiveness, we conduct experiments on the LCR benchmark Oolong~\cite{bertsch2025oolong} using three different backbone models. MEMO consistently outperforms representative APO baselines, achieving average improvements ranging from 1\% to 4\% over the strongest baselines across different model settings. Ablation studies and case analyses further validate the effectiveness of MEMO’s key components and provide insights into its optimization behavior under long-context constraints.

Overall, our contributions are summarized as follows: (1) we identify the challenges of applying APO to LCR tasks, where long contexts restrict joint reflection and lead to noisy optimization signals; (2) we propose MEMO, a memory-guided framework that accumulates recurring error signals across individual reflections to enable stable and context-efficient prompt optimization; and (3) we demonstrate consistent improvements over representative APO baselines on both splits of the Oolong benchmark, supported by comprehensive ablation studies and analyses.

\section{MEMO: Memory-Guided Error Momentum}
\subsection{Overview}

\begin{figure}
    \centering
    \includegraphics[width=\linewidth]{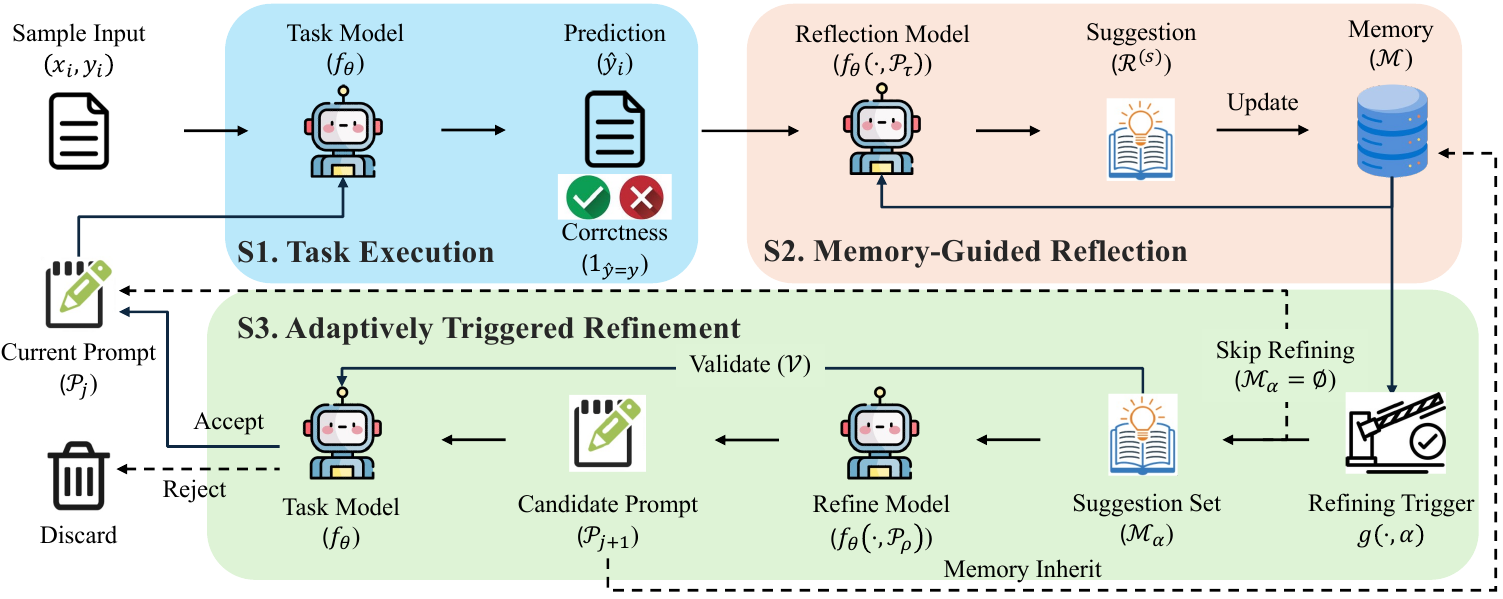}
    \caption{Overview of Memory-Guided Error Momentum for Prompt Optimization (MEMO)}
    \label{fig:memo_diagram}
    \vspace{-2mm}
\end{figure}

We develop MEMO on top of the existing APO framework~\cite{pryzant2023automatic}. MEMO consists of three main components: task execution, memory-guided reflection, and adaptively triggered refinement. Fig.~\ref{fig:memo_diagram} provides an overview of the MEMO framework. Specifically, the prompt $\mathcal{P}_j$ is optimized through an iterative process. At the $j$-th iteration, $\mathcal{P}_j$ is concatenated with a batch of examples $\mathcal{B}=\{(x_i,y_i)\mid 0\leq i<|\mathcal{B}|\}$ sampled from the training dataset $\mathcal{D}_{\mathrm{train}}$, where $x_i$ denotes the task input and $y_i$ denotes the corresponding ground-truth response. During task execution, the model takes the prompt and sampled examples as input and generates a prediction $\hat{y}_i$ for each example, which is subsequently used for reflection. Unlike prior approaches that identify the model’s strengths and weaknesses primarily by comparing $\hat{y}_i$ with $y_i$ within the current batch, MEMO additionally incorporates memory $\mathcal{M}$ as prior knowledge to guide the reflection process toward more consistent and informative conclusions. Once the reflection feedback is generated, it is used to update the memory, which accumulates observations about the model’s behavior across optimization iterations. Based on the updated memory, MEMO performs adaptively triggered refinement, which also differs from conventional APO methods in three key aspects. First, rather than refining the prompt solely based on transient reflection signals from the current batch, MEMO generates the new prompt $\mathcal{P}_{j+1}$ using aggregated evidence about the model’s recurring behaviors retrieved from memory. Second, prompt refinement is not performed at every iteration. Instead, it is governed by an adaptive triggering function $g$, which determines whether the accumulated evidence is sufficiently strong to warrant a prompt update. This mechanism prevents the optimization process from overreacting to noisy or batch-specific reflection signals. Third, once $\mathcal{P}_{j+1}$ is generated, MEMO employs a memory inheritance mechanism to transfer relevant knowledge from the existing memory to the next optimization stage, avoiding the need to reconstruct the memory from scratch. In the following sections, we describe each component in detail, while the overall MEMO algorithm is summarized in Appx.~\ref{appx:algo_memo}.

\subsection{Task Execution and Memory Initialization}

In MEMO, both task-execution results $\hat{y}$ and the reflection memory $\mathcal{M}$ are provided to the subsequent reflection step. During task execution, the current prompt $\mathcal{P}_{j}$ and each query $x_i$ are fed into the model to obtain $\hat{y}_i=f_{\theta}(x_i,\mathcal{P}_{j})$, where $f_\theta$ denotes the LLM with frozen parameters $\theta$. APO treats $\mathcal{P}$ as the optimizable component and iteratively refines it. Inspired by momentum SGD~\cite{sutskever2013importance}, which stabilizes optimization by accumulating historical gradients across batches, MEMO introduces a memory unit that aggregates historical optimization signals by integrating prior and newly generated reflections.

\begin{wrapfigure}{r}{0.4\columnwidth}
    \vspace{-6mm}
    \centering
    \begin{minipage}{0.92\columnwidth}
    \begin{lstlisting}[basicstyle=\ttfamily\scriptsize]
{
  "error_mode":[
  {"error_id":0,
   "description":"<error summary>", 
   "samples":[
     {"sample_id"0:,
       "detail":"<case details>"}
   ],
   "popularity":5, "age":20}
  ],
 "success_pattern":[
   {"success_id":0,
    ...}
  ],
  "sample":[
    {"sample_id":0,
     "input":<query text>,
     "output":<LLM prediction>,
     "score":<evaluation result>},
     ...
  ],
}
    \end{lstlisting}
    \end{minipage}
    \vspace{-4mm}
    \caption{Illustration of MEMO’s structured reflection memory design.}
    \label{fig:memory_json}
    \vspace{-10mm}
\end{wrapfigure}

Rather than storing reflections as unstructured raw text~\cite{yuksekgonul2025optimizing}, MEMO organizes them into a hierarchical memory with two top-level categories: error modes, $\mathcal{M}^{(-)}$ and success patterns, $\mathcal{M}^{(+)}$, derived from failed and successful examples, respectively. Each item saved in either $\mathcal{M}^{(+)}$ or $\mathcal{M}^{(-)}$, contains four fields: description $d$, sample details $\mathcal{X}$, popularity $p$, and age $a$. $d$ summarizes the identified pattern, while $\mathcal{X}$ record associated historical samples and explain their failures or successes. $p$ measures how frequently a pattern occurs, and $a$ tracks how long it persists in memory. Items exceeding an age threshold are removed, as they may represent signals that are either difficult to exploit or insufficiently recurring, thereby freeing capacity for newly emerging patterns. The memory is initialized as empty and continuously maintained through the update and inheritance mechanisms described in the following sections. An example memory item is shown in Fig.~\ref{fig:memory_json}.

\subsection{Memory-Guided Reflection and Memory Updates}

In MEMO, reflection is performed independently in parallel for each sample $(x_i,y_i,\hat{y}_i)$, avoiding the context window limitations of joint reflection in existing APO methods. To retain cross-sample information, MEMO provides the memory $\mathcal{M}$ as prior knowledge. We use separate reflection instructions for successful and failed samples: successful samples are provided with the success-pattern memory $\mathcal{M}^{(+)}$, while failed samples are provided with the error-mode memory $\mathcal{M}^{(-)}$. Detailed instructions are provided in Appx.~\ref{appx:prompt}.

For each sample, the reflection model returns the IDs of relevant existing memory items and proposes new error modes or success patterns when the existing memory cannot fully explain the observed outcome. A sample may be associated with multiple items, and these many-to-many associations are maintained in the $m_s$ field. Let
$\mathcal{I}^{(+)}=\{i\mid y_i=\hat{y}_i\},\ \mathcal{I}^{(-)}=\{i\mid y_i\neq\hat{y}_i\}$ denote the successful and failed samples in batch $\mathcal{B}$, respectively. The parallel reflection process is formulated as
\begin{equation}
\label{eq:reflect}
\mathcal{R}^{(s)}=\{
f_{\theta}(x_i,y_i,\hat{y}_i,\mathcal{M}^{(s)},\mathcal{P}_{\tau}^{(s)})\ |\ i\in\mathcal{I}^{(s)}\}, \quad s\in\{+,-\}
\end{equation}
where $\mathcal{P}_{\tau}^{(s)}$ and $\mathcal{R}^{(s)}$ denote the reflection instruction and outputs for success ($s=+$) or failure ($s=-$) cases. MEMO then updates the memory with the resulting reflections. Existing items are updated according to the returned item IDs, while newly proposed patterns are first passed to a summarization model to merge semantically redundant items before being added to memory. Specifically, we represent $k$-th memory item as $m_k=(d_k,\mathcal{X}_k,p_k,a_k)$, where $d_k$, $\mathcal{X}_k$, $p_k$, and $a_k$ denote its description, associated samples, popularity, and age, respectively. Given the newly associated samples $\Delta\mathcal{X}_k$ from the current batch, an existing item is updated as
\begin{equation}
m_k \leftarrow
\left(
d_k,;
\mathcal{X}_k\cup\Delta\mathcal{X}_k,;
p_k+|\Delta\mathcal{X}_k|,;
a_k+|\mathcal{B}|
\right).
\end{equation}
Here, memory is updated batch by batch, and age is measured by the number of samples processed since an item entered the memory; hence, $a_k$ increases by $|\mathcal{B}|$ after each update. Finally, items exceeding a predefined age threshold $\beta$ are pruned:
\begin{equation}
\label{eq:update}
\mathcal{M}
\leftarrow
\{
m_k\in\mathcal{M}\mid a_k<\beta
\}.
\end{equation}
Analogous to the decay effect in momentum SGD~\cite{sutskever2013importance}, this pruning mechanism limits the influence of outdated optimization signals and keeps the memory focused on relatively recent and relevant patterns.

\subsection{Adaptive-Triggered Refinement and Memory Inheritance}

Existing APO methods~\cite{pryzant2023automatic} typically refine the prompt after each reflection step by incorporating all observed errors from the current batch, regardless of their frequency. Directly applying this strategy to MEMO by incorporating all items in $\mathcal{M}$ may amplify noise from incidental error patterns, as these patterns can persist in memory and repeatedly influence subsequent reflections. To mitigate this issue, MEMO activates only memory items whose popularity exceeds a frequency threshold $\alpha$: $\mathcal{M}_{\alpha}=\{m_k\in\mathcal{M}\mid p_k\geq\alpha\}$. The refinement model then generates a candidate prompt as $\tilde{\mathcal{P}}_{j+1}
=f_{\theta}(\mathcal{P}_{j},\mathcal{M}_{\alpha},\mathcal{P}_{\rho})$, where $\mathcal{P}_{\rho}$ denotes the refinement instruction. MEMO validates the candidate on the success and failure samples associated with $\mathcal{M}_{\alpha}$ to verify that the targeted patterns are improved without sacrificing previously successful behaviors. Let $\mathcal{V}(\mathcal{P},\mathcal{M}_{\alpha})$ denote this validation score. The prompt is updated as

\vspace{-5mm}
\begin{equation}
\label{eq:refine}
\mathcal{P}_{j+1} = \begin{cases}
\tilde{\mathcal{P}}_{j+1},
& \mathcal{V}(\tilde{\mathcal{P}}_{j+1},\mathcal{M}_{\alpha}) >
\mathcal{V}(\mathcal{P}_{j},\mathcal{M}{_\alpha}),\\
\mathcal{P}_{j},
& \text{otherwise}.
\end{cases}
\end{equation}

Thus, only candidates that pass validation are accepted and trigger the subsequent memory inheritance step. Since $\mathcal{P}_{j+1}$ is refined from $\mathcal{P}_{j}$, previously identified error modes and success patterns may remain relevant under the new prompt. Rather than rebuilding memory from scratch, MEMO introduces memory inheritance to preserve this historical knowledge while re-evaluating its relevance. Specifically, MEMO resets the popularity of inherited items to zero while retaining their descriptions and historical information: $\overline{\mathcal{M}}_{j} = \{(d_k, \varnothing, 0,a_k)\mid (d_k,\mathcal{X}_k,p_k,a_k)\in\mathcal{M}_{j}\}$. Using the execution results of $\mathcal{P}_{j+1}$, MEMO then re-reflects on the recorded samples with $\overline{\mathcal{M}}_{j}$ as prior knowledge and reassociates each sample with inherited or newly identified patterns. This reconstructs item popularity under the new prompt while allowing previously identified patterns to persist, disappear, or evolve. Formally, the memory inheritance can be expressed as:

\vspace{-4mm}
\begin{equation}
\label{eq:inherit}
\mathcal{M}_{j+1} = \operatorname{Update}(\overline{\mathcal{M}}_{j},\operatorname{Reflect}(\mathcal{X}_{j},\mathcal{P}_{j+1},\overline{\mathcal{M}}_{j})),
\end{equation}

where $\mathcal{X}_{j}$ denotes the recorded samples associated with the current memory $\mathcal{M}_j$. The resulting $(\mathcal{P}_{j+1},\mathcal{M}_{j+1})$ pair is stored in the optimization history. Finally, following prior work~\cite{agrawal2026gepa}, MEMO maintains a Pareto front over the prompts explored during optimization. Prompts are evaluated sample-wise on the validation set, and Pareto-optimal candidates are retained in the optimization history. The seed prompt for the next iteration is sampled from this set with probabilities weighted by validation performance. Further details of the candidate selection process are provided in Appx.~\ref{appx:algo_pareto}.

\section{Experiment}
\subsection{Dataset}

To investigate the effectiveness of existing APO methods on LCR tasks, we conduct experiments on the Oolong benchmark~\cite{bertsch2025oolong}, covering both its synthetic and real-world splits. Both splits comprise diverse question-answering tasks that require models to comprehend and reason over long-context inputs of up to 128K tokens. In particular, Oolong emphasizes multi-step reasoning over long contexts, requiring models to first derive intermediate conclusions from the provided context and subsequently reason over these intermediate results to produce the final answer. 
We follow the original validation and test splits of Oolong, where the question types and context topics do not overlap across the two splits. This setting enables us to evaluate whether prompts optimized on the validation tasks can generalize to unseen tasks at test time. Since Oolong does not provide a dedicated training split, we further partition the original validation split by sampling 500 examples for prompt optimization and 50 examples for validation. The resulting optimized prompts are then evaluated on the full original test split. Detailed dataset statistics and example questions are provided in Appx.~\ref{appx:dataset}.

\subsection{Settings}

To demonstrate the effectiveness of MEMO, we select two representative and widely used APO methods, TextGrad~\cite{yuksekgonul2025optimizing} and GEPA~\cite{agrawal2026gepa}, as baselines. For both methods, we consider two reflection batch sizes, $|\mathcal{B}|\in{1,4}$. We do not further increase the batch size, as larger batches lead to a 100\% reflection failure rate in some settings, such as GEPA with Gemma4-26B-A3B. In contrast, MEMO is less constrained by the reflection batch size; therefore, we uniformly set $|\mathcal{B}|=4$ across all experiments. We set the trigger threshold to $\alpha=10$ and the pruning threshold to $\beta=64$. For all optimization methods, the total rollout budget is fixed at 1,000 to ensure a fair comparison.

For the backbone models, we select three LLMs spanning different model scales, context-window lengths, and model families: Ministral3-8B~\cite{liu2026ministral}, OSS-20B~\cite{openai2025gptoss120bgptoss20bmodel}, and Gemma4-26B-A3B~\cite{gemmateam2026gemma4}. We use the instruction-tuned variants of Ministral3-8B and Gemma4-26B-A3B, both of which support a maximum context window of 256K tokens, while OSS-20B supports up to 128K tokens. For OSS-20B and Gemma4-26B-A3B, we evaluate a self-evolution setting, in which the same model is used throughout all stages of prompt optimization, including task execution, outcome reflection, and prompt refinement. For Ministral3-8B, we investigate a cross-model evolution setting, where Ministral3-8B serves as the task model and OSS-20B performs outcome reflection and prompt refinement. This setting reflects a common APO scenario in which a stronger model is employed to optimize prompts for a smaller task model. In addition, we report the performance of each backbone model using the original task prompt without optimization, denoted as Raw.

For all backbone models, we use their default generation configurations, including temperature and top-$p$, and set the maximum generation length to 8,196 tokens for task execution, reflection, and refinement. The only exception is the reasoning-effort setting of OSS-20B during task execution. We observe that its default reasoning effort often produces lengthy reasoning traces, particularly for long-context inputs, resulting in frequent output truncation under the generation-token limit. Consequently, the measured performance may be dominated by truncation frequency rather than the quality of the optimized prompt. To mitigate this confounding factor, we set the reasoning effort of OSS-20B to low during task execution while retaining its default setting for reflection and refinement. All experiments are conducted using four NVIDIA A100 GPUs. To reduce the influence of generation randomness, we repeat each experiment three times and report the average performance across runs.

\subsection{Evaluation}

To evaluate the effectiveness of different PO methods, we apply the optimized prompt produced by each method to all test samples and assess the correctness of the generated responses. Following the evaluation protocol and implementation provided by the original benchmark\footnote{\url{https://github.com/abertsch72/oolong}}, we parse each model response to extract either a categorical tag or a numerical value and compare it against the ground-truth answer. For categorical answers, where each tag corresponds to a predefined category specified in the task instructions, we assign a score of 1 if the predicted tag matches the ground-truth tag and 0 otherwise. For numerical answers, which typically arise from statistical or counting-based reasoning tasks, we follow the benchmark’s exponential normalization scheme to transform the absolute difference between the predicted and ground-truth values into a normalized score. We then average the scores across all test samples, including both categorical and numerical answer types, and report the resulting value as the overall performance. To further investigate the impact of context length on PO performance, we partition the test samples into context-length bins and report the performance within each bin separately. For Oolong-Synth, we consider context-length bins of 8K, 16K, 32K, 64K, and 128K tokens, while for Oolong-Real, we use bins of 55K, 118K, and 128K tokens. Since backbone models such as OSS-20B support a maximum context length of 128K tokens, we use 128K as the maximum context length throughout our experiments.

\subsection{Result}

In Tab.~\ref{tab:main}, we compare MEMO with two representative APO baselines, GEPA and TextGrad, under two optimization batch sizes, $|\mathcal{B}|\in{1,4}$. From the results, we make the following observations. First, both GEPA and TextGrad face substantial challenges when applied to LCR tasks. Comparing their performance across different batch sizes, we find that $|\mathcal{B}|=4$ outperforms $|\mathcal{B}|=1$ in only 5 out of 12 cases. An examination of the optimization logs reveals that this limitation is largely attributable to the high failure rate during reflection with larger batches. Consequently, a substantial portion of task rollouts are wasted on failed reflections and therefore do not contribute to subsequent prompt updates. Second, although reducing the batch size to $|\mathcal{B}|=1$ largely alleviates the context-window constraint, the restricted reflection scope limits optimization effectiveness. As shown in Tab.\ref{tab:main}, while single-example reflection improves performance in some settings, the optimized prompts outperform the raw prompt in only 5 out of 12 cases. This result highlights the limitations of existing APO methods under small reflection batch sizes, where optimization signals derived from individual examples can be overly localized and noisy. We provide a more detailed analysis of this issue in \S~\ref{sec:case}. Finally, MEMO consistently achieves leading performance across different datasets and backbone models, demonstrating its effectiveness and generalizability across diverse long-context reasoning tasks. Notably, the cross-model optimization setting using OSS-20B to optimize prompts for Ministral3-8B yields particularly substantial gains on Oolong-Synth. This improvement can be attributed to the considerable performance gap between the two models under the raw prompt, which allows OSS-20B to provide more informative optimization signals for improving the instructions used by Ministral3-8B. In contrast, on Oolong-Real, the two models exhibit relatively similar performance under the raw prompt, leaving less room for improvement through cross-model optimization and consequently resulting in smaller performance gains.

\begin{table}[]
\caption{Comparison of MEMO with the baseline methods GEPA and TextGrad across three task models on both splits of the Oolong dataset. The best and second-best results are highlighted in \textbf{bold} and \underline{underlined}, respectively. $|\mathcal{B}|$ denotes the batch size used during optimization.}
\label{tab:main}
\resizebox{\textwidth}{!}{
\begin{tabular}{@{}cc|cccccc|cccc@{}}
\toprule
\multirow{2}{*}{\textbf{Model}} & \multirow{2}{*}{\textbf{Method}} & \multicolumn{6}{c|}{\textbf{Oolong-Synth}} & \multicolumn{4}{c}{\textbf{Oolong-Real}} \\ \cmidrule(l){3-12} 
 &  & \multicolumn{1}{c|}{\ \ \ Avg.\ \ \ } & \ \ \ \ 8 \ \ \ & \ \ \ 16 \ \ \ & \ \ \ 32 \ \ \ & \ \ \ 64 \ \ \ & \ \ \ 128 \ \ \ & \multicolumn{1}{c|}{\ \ \ Avg.\ \ \ } & \ \ \ 55 \ \ \ & \ \ \ 118 \ \ \ & \ \ \ 128 \ \ \ \\ \midrule
\multirow{7}{*}{Ministral3-8B} & Raw & \multicolumn{1}{c|}{36.06} & 50.14 & 38.05 & 33.45 & 29.39 & 29.26 & \multicolumn{1}{c|}{22.04} & \underline{33.41} & 19.18 & 13.54 \\ \cmidrule(l){2-12} 
 & GEPA[$|\mathcal{B}|=1$] & \multicolumn{1}{c|}{\underline{43.90}} & \underline{54.69} & \underline{45.24} & \underline{43.16} & \underline{40.49} & \underline{35.93} & \multicolumn{1}{c|}{20.54} & 27.96 & 17.11 & \underline{16.55} \\
 & GEPA[$|\mathcal{B}|=4$] & \multicolumn{1}{c|}{34.69} & 48.07 & 37.38 & 29.76 & 30.05 & 28.17 & \multicolumn{1}{c|}{23.02} & 33.03 & 20.33 & 15.69 \\ \cmidrule(l){2-12} 
 & TextGrad[$|\mathcal{B}|=1$] & \multicolumn{1}{c|}{34.52} & 47.84 & 37.46 & 30.04 & 28.15 & 29.09 & \multicolumn{1}{c|}{\underline{23.11}} & 32.49 & \textbf{20.73} & 16.11 \\
 & TextGrad[$|\mathcal{B}|=4$] & \multicolumn{1}{c|}{39.77} & 52.14 & 42.52 & 36.73 & 33.70 & 33.78 & \multicolumn{1}{c|}{22.65} & 32.23 & \underline{20.44} & 15.28 \\ \cmidrule(l){2-12} 
 & MEMO & \multicolumn{1}{c|}{\textbf{47.01}} & \textbf{57.71} & \textbf{47.64} & \textbf{47.97} & \textbf{43.29} & \textbf{38.43} & \multicolumn{1}{c|}{\textbf{23.34}} & \textbf{33.87} & 19.48 & \textbf{16.66} \\ \midrule
\multirow{7}{*}{OSS-20B} & Raw & \multicolumn{1}{c|}{45.23} & \underline{72.76} & 51.43 & 37.51 & 30.58 & 33.88 & \multicolumn{1}{c|}{20.73} & 30.75 & 16.12 & 15.30 \\ \cmidrule(l){2-12}
 & GEPA[$|\mathcal{B}|=1$] & \multicolumn{1}{c|}{35.62} & 55.94 & 33.89 & 31.85 & 28.32 & 28.07 & \multicolumn{1}{c|}{\underline{22.05}} & \textbf{34.13} & \textbf{18.88} & 13.15 \\
 & GEPA[$|\mathcal{B}|=4$] & \multicolumn{1}{c|}{\underline{46.58}} & 72.30 & \underline{51.79} & 39.50 & 33.43 & \textbf{35.91} & \multicolumn{1}{c|}{20.95} & 31.00 & 16.66 & 15.20 \\ \cmidrule(l){2-12}
 & TextGrad[$|\mathcal{B}|=1$] & \multicolumn{1}{c|}{45.94} & 71.25 & 50.78 & 38.66 & \underline{34.88} & 34.14 & \multicolumn{1}{c|}{21.43} & 31.91 & 16.42 & 15.96 \\
 & TextGrad[$|\mathcal{B}|=4$] & \multicolumn{1}{c|}{45.67} & 70.69 & 49.18 & \underline{39.86} & 33.94 & \underline{34.70} & \multicolumn{1}{c|}{21.25} & 31.77 & 15.72 & 16.28 \\ \cmidrule(l){2-12}
 & MEMO & \multicolumn{1}{c|}{\textbf{47.75}} & \textbf{74.67} & \textbf{52.80} & \textbf{41.27} & \textbf{35.85} & 34.15 & \multicolumn{1}{c|}{\textbf{23.42}} & \underline{33.26} & \underline{18.56} & \textbf{18.45} \\ \midrule
\multirow{7}{*}{\begin{tabular}[c]{@{}c@{}}Gemma4-26B\\ -A3B\end{tabular}} & Raw & \multicolumn{1}{c|}{59.72} & 81.11 & \underline{74.91} & \textbf{59.22} & 46.51 & 36.85 & \multicolumn{1}{c|}{\underline{30.53}} & 44.09 & \textbf{26.52} & \underline{20.99} \\ \cmidrule(l){2-12} 
 & GEPA[$|\mathcal{B}|=1$] & \multicolumn{1}{c|}{59.32} & 79.64 & 69.22 & 58.56 & 48.14 & \underline{41.04} & \multicolumn{1}{c|}{30.35} & \underline{44.84} & 25.62 & 20.59 \\
 & GEPA[$|\mathcal{B}|=4$] & \multicolumn{1}{c|}{59.12} & \underline{81.59} & 72.56 & 56.43 & 48.98 & 36.06 & \multicolumn{1}{c|}{27.56} & 41.00 & 22.43 & 19.26 \\ \cmidrule(l){2-12} 
 & TextGrad[$|\mathcal{B}|=1$] & \multicolumn{1}{c|}{59.42} & 77.13 & 64.53 & 56.80 & 52.02 & \textbf{46.60} & \multicolumn{1}{c|}{25.06} & 37.51 & 20.26 & 17.42 \\
 & TextGrad[$|\mathcal{B}|=4$] & \multicolumn{1}{c|}{\underline{59.83}} & 81.27 & 73.21 & 58.30 & \textbf{49.43} & 36.95 & \multicolumn{1}{c|}{28.35} & 43.71 & 21.39 & 19.94 \\ \cmidrule(l){2-12} 
 & MEMO & \multicolumn{1}{c|}{\textbf{61.21}} & \textbf{82.54} & \textbf{76.14} & \underline{59.10} & \underline{49.02} & 39.25 & \multicolumn{1}{c|}{\textbf{31.31}} & \textbf{45.40} & \underline{26.01} & \textbf{22.52} \\ \bottomrule
\end{tabular}}
\end{table}

\subsection{Ablation Study}

\begin{figure}
     \centering
     \begin{subfigure}[b]{0.495\textwidth}
         \centering
         \includegraphics[width=\textwidth]{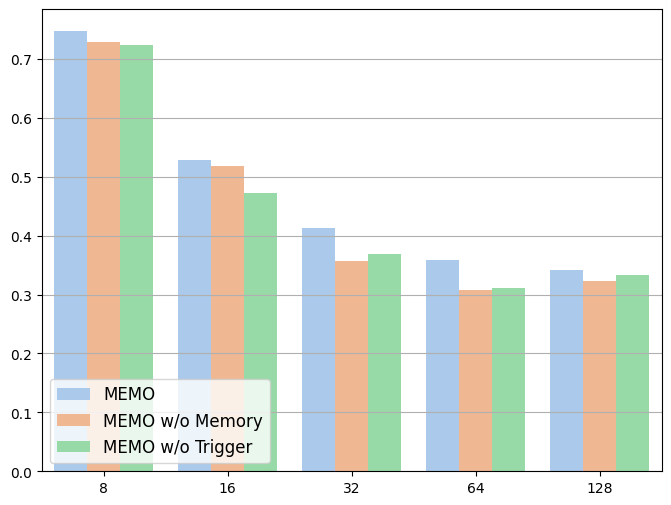}
         \caption{OSS-20B}
         \label{fig:oss}
     \end{subfigure}
     \hfill
     \begin{subfigure}[b]{0.495\textwidth}
         \centering
         \includegraphics[width=\textwidth]{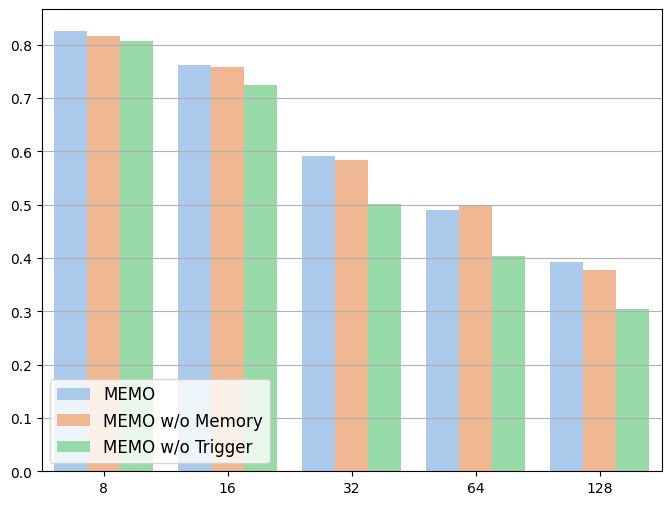}
         \caption{Gemma4-26B-A3B}
         \label{fig:gemma4}
     \end{subfigure}
     \caption{The ablation performance of MEMO two task models on Oolong-synth dataset.}
     \label{fig:abla}
     \vspace{-2mm}
\end{figure}

In addition to evaluating the overall performance, we conduct ablation studies on both the memory module and the adaptive refinement triggering mechanism in MEMO to assess their individual contributions. Specifically, to ablate the triggering mechanism, we set the refinement threshold to $\alpha=1$, such that prompt refinement is triggered whenever a new reflection is generated. To ablate the memory module, we remove the item-level summaries retrieved from memory when performing reflection. We conduct these experiments on the synth split of the Oolong dataset, using OSS-20B and Gemma4-26B-A3B as both the task and optimization models. The ablation results are presented in Fig.~\ref{fig:abla}. From the table, we make two main observations. First, removing the memory component consistently degrades performance, demonstrating the effectiveness of incorporating historical error information into the reflection process. Second, removing the adaptive triggering mechanism leads to a substantially larger performance drop than ablating the memory module. To better understand this behavior, we further examine the optimization logs and find that, when refinement is performed without selective triggering, infrequent but noisy or erroneous signals stored in memory can be prematurely incorporated into prompt updates and subsequently propagated across optimization iterations. As a result, these unreliable signals may interfere with subsequent reflection and refinement, ultimately degrading optimization performance. These results highlight an important consideration when incorporating memory into prompt optimization: while memory facilitates the accumulation of historical optimization signals, an appropriate filtering mechanism is essential to distinguish recurring patterns from incidental noise and prevent unreliable signals from influencing prompt updates.

\subsection{Case Study}
\label{sec:case}

To better understand how the design of MEMO influences optimization outcomes, we present the prompts optimized by GEPA[$|\mathcal{B}|=1$] and MEMO in Fig.~\ref{fig:case}. The resulting prompts reveal a clear distinction between the two methods. GEPA[$|\mathcal{B}|=1$] tends to produce more question-specific instructions, primarily targeting particular task patterns encountered during optimization and, in some cases, constraining predictions to specific answer categories. For example, as shown in the figure, GEPA explicitly instructs the model to classify instances into a fixed set of six categories, overlooking other valid answer spaces, such as spam and ham, required by different questions in the same dataset. While such instructions may improve performance on questions similar to those encountered during optimization, they risk overfitting to individual samples and may generalize poorly to other question types. In contrast, MEMO produces more general and comprehensive instructions by capturing recurring patterns across diverse training samples. Even when task-specific patterns are incorporated, they are typically framed as illustrative examples rather than restrictive rules. Consequently, the resulting prompts are less dependent on individual optimization samples and better positioned to generalize to unseen questions in the test set.

\begin{figure}
\centering

\begin{minipage}[t]{0.49\textwidth}
\begin{promptbox}{(a) GEPA[$|\mathcal{B}|=1$]}
\scriptsize
\ttfamily

You are an analytical assistant.  On the text supplied below, you must: 1. **Extract all questions**  
   - Every line that contains a question begins with the word `Instance:`.  
   - Take the text that follows `Instance:` (trim leading/trailing spaces) as the question.

2. \highlightred{Classify each question into one} of six categories using the following priority order – the first rule that matches determines the category.
   | Priority | Category | Trigger description (case‑insensitive) |
   | 1 | **abbreviation** | The question contains the phrase `stand for`, `means`, or `abbreviation for`, or matches the regex `what does [A-Z]{2,} (mean|means)` |
   | 2 | **numeric value** | The question contains any digit (`\d`) or the phrases `how many`, `what is the number`, `what is the age`|
   | 3 | **location** | The question starts with `Where`, or contains the phrases `what city`, `what country`, or any single word from a predefined list of geography names (states, cities, landmarks, “park”, “river”, etc.) |
   | 4 | **human being** | The question starts with `Who` and includes a verb that identifies a human act such as `invented`, `sang`, `wrote`, `directed`, `created`, `played`, `designed`, `captured`, etc. |
   | 5 | **entity** | The question contains the phrase `what is the name of`, `what person`, `who was`, or any other clear reference to a proper noun not matched by previous rules. |
   | 6 | **description and abstract concept** | Any question that does not match any of the above rules. |

3. **Count** how many questions belong to each category.

4. **Output** \highlightred{the results exactly in this format} (one line per category, category name followed by a colon, a space, then the integer count).  Do not include any extra text, commentary, or punctuation.

\end{promptbox}
\end{minipage}%
\hfill%
\begin{minipage}[t]{0.49\textwidth}
\begin{promptbox}{(b) MEMO}
\scriptsize
\ttfamily

You are an expert assistant tackling a long‑context reasoning task.

**Instructions**
1. Read the entire dataset once, identify every unit that requires classification (e.g., each question, message, or data point).  \highlightgreen{Write the unit and its predicted label} on a new line, in the format: `Unit: <text> -> Label: <label>` – *do not merge or omit any units*. 

2. Create a second pass that tallies every unique label: for each distinct label, list the count, and provide a short justification that the tally is correct (e.g., "Count verified by matching each unit listed in pass 1").  Output as `Label: <label> — Count: <number> – Verified: <yes/no> ". 

3. Cross‑check that the sum of all counts equals the number of units processed in step 1; if it does not, flag an error and correct it. 

4. Do not make any estimates, guesses, or approximations; use only evidence from the data. 

5. When a unit could be interpreted in more than one way, resolve the ambiguity by using contextual clues that are explicitly present in the unit (\highlightgreen{e.g.,} promotional offers, phone numbers, monetary amounts, dates, repeated user IDs, location names, names of events).  \highlightgreen{For example}, a message containing a phone number and a prize offer should be labeled spam; a question containing city names should be labeled location. 

6. The final answer must appear on a single line in the exact format: `Answer: <your answer>` 

7. Do not include any additional text, commentary, or formatting beyond the single line “Answer: …”.

Follow these rules precisely to produce a correct, concise, and verifiable response.
\end{promptbox}
\end{minipage}

\caption{Qualitative comparison of the optimized prompts produced by GEPA[$|\mathcal{B}|=1$] and MEMO. Text highlighted in \highlightred{red} and \highlightgreen{green} indicates localized and generalizable patterns, respectively.}
\label{fig:case}
\vspace{-2mm}
\end{figure}

\section{Related Work}
\subsection{Long Context Reasoning}

Long-context reasoning (LCR) has recently emerged as an important research direction for LLMs, driven by the increasing complexity of real-world tasks and the growing amount of contextual information they require~\cite{liu2025comprehensive}. Despite substantial advances in long-context modeling, recent benchmarks consistently show that LLMs still struggle with LCR tasks~\cite{bai2025longbench}. The factors underlying these limitations are multifaceted, motivating recent studies to improve LCR capabilities from several perspectives. One straightforward direction is to fine-tune LLMs on long-context corpora, addressing the limited exposure to long sequences during pre-training~\cite{chen2024longlora}. Beyond simply extending the training context, recent studies have identified multiple capabilities that are critical to successful LCR, including information retrieval, memory, summarization, and multi-step reasoning. Accordingly, multi-task training strategies have been explored to jointly strengthen these capabilities and improve models’ ability to solve complex long-context problems~\cite{xiao2026decomposition}. Another line of work leverages the agentic capabilities of LLMs rather than requiring a single model invocation to process and reason over the entire context. These approaches decompose an LCR task into multiple subproblems and solve them through iterative or recursive LLM calls, where each step focuses on a specific portion of the context or reasoning process and the intermediate results are subsequently aggregated to derive the final answer~\cite{zhang2025recursive}. Finally, architectural approaches have explored improved attention mechanisms and positional encoding schemes to alleviate the inherent limitations of Transformer architectures when processing increasingly long sequences~\cite{lin2024infinite}.

\subsection{Automatic Prompt Optimization}

Prompt optimization has been widely recognized as an effective means of improving LLM performance across diverse tasks~\cite{ramnath2025systematic}. However, manually tuning prompts or relying on heuristic search is often inefficient and difficult to scale to rapidly emerging tasks. To address this limitation, recent studies have explored automatic prompt optimization (APO), leveraging the self-reflection and instruction-following capabilities of LLMs to iteratively improve prompts. Representative methods such as APO~\cite{pryzant2023automatic} and TextGrad~\cite{yuksekgonul2025optimizing} employ an optimizer LLM to reflect on the observed rollouts of a task model, identify potential sources of error, and subsequently refine the prompt to address these deficiencies. This reflection-and-refinement process can be interpreted as a form of gradient-based optimization in the textual space, where prompts serve as external, optimizable parameters of the model~\cite{yuksekgonul2025optimizing}. Building upon this paradigm, subsequent studies have introduced more sophisticated optimization strategies. For example, GEPA~\cite{agrawal2026gepa} formulates prompt optimization as an evolutionary process and incorporates genetic operators, such as mutation and merging, to generate improved prompt candidates. Meanwhile, various candidate-selection mechanisms, including Pareto-front-based selection, have been introduced to better balance exploration and exploitation throughout the optimization process~\cite{agrawal2026gepa}. Beyond directly modifying prompt instructions, another line of work maintains external memories or error repositories that accumulate knowledge from previous failures~\cite{zhang2026agentic}. At inference time, relevant historical feedback is retrieved and incorporated into the model context, allowing the model to avoid recurring errors on similar inputs. Collectively, these approaches demonstrate the potential of leveraging LLM-generated feedback and accumulated experience for automated prompt adaptation. 

\section{Conclusion}
In this work, we propose MEMO, a memory-guided prompt optimization framework designed to address the localized and noisy optimization signals that arise when applying APO to LCR tasks. MEMO introduces an error-frequency memory unit that accumulates textual feedback across individual reflections, enabling recurring error patterns to be captured without jointly processing multiple long-context examples. Moreover, by tracking error frequencies and triggering prompt refinement only when recurring errors exceed a predefined threshold, MEMO suppresses stochastic, sample-specific feedback and promotes more generalizable prompt optimization. Experiments on both the synthetic and real-world splits of the Oolong benchmark demonstrate that MEMO consistently outperforms representative APO baselines across different backbone models. Our results further show that MEMO remains effective under both self-evolution and cross-model evolution settings, demonstrating its robustness across different optimization configurations. Overall, this work highlights the potential of memory-guided error accumulation as an effective mechanism for overcoming context-window constraints, mitigating sample-specific local optimization, and improving the effectiveness of APO for long-context reasoning tasks.

\section*{Limitation}
Several aspects of MEMO could be further explored. First, although Oolong provides diverse tasks requiring reasoning over long contexts, evaluating MEMO on additional LCR benchmarks and application domains would provide stronger evidence of its generalizability. Second, due to the substantial computational cost of iterative optimization over long-context inputs, our experiments primarily focus on relatively small- to medium-scale backbone models, leaving MEMO’s effectiveness on substantially larger and more capable models to be further investigated. Future work could extend the evaluation along these directions to further assess the generalizability and scalability of MEMO.

\bibliographystyle{unsrt}
\bibliography{reference}

@inproceedings{agrawal2026gepa,
  title={Gepa: Reflective prompt evolution can outperform reinforcement learning},
  author={Agrawal, Lakshya A and Tan, Shangyin and Soylu, Dilara and Ziems, Noah and Khare, Rishi and Opsahl-Ong, Krista and Singhvi, Arnav and Shandilya, Herumb and Ryan, Michael J and Jiang, Meng and others},
  booktitle={International Conference on Learning Representations},
  volume={2026},
  pages={8479--8565},
  year={2026}
}

@article{wu2025evolver,
  title={Evolver: Self-evolving llm agents through an experience-driven lifecycle},
  author={Wu, Rong and Wang, Xiaoman and Mei, Jianbiao and Cai, Pinlong and Fu, Daocheng and Yang, Cheng and Wen, Licheng and Yang, Xuemeng and Shen, Yufan and Wang, Yuxin and others},
  journal={arXiv preprint arXiv:2510.16079},
  year={2025}
}

@article{tao2024survey,
  title={A survey on self-evolution of large language models},
  author={Tao, Zhengwei and Lin, Ting-En and Chen, Xiancai and Li, Hangyu and Wu, Yuchuan and Li, Yongbin and Jin, Zhi and Huang, Fei and Tao, Dacheng and Zhou, Jingren},
  journal={arXiv preprint arXiv:2404.14387},
  year={2024}
}

@article{yan2026openskill,
  title={OpenSkill: Open-World Self-Evolution for LLM Agents},
  author={Yan, Zhiling and Song, Dingjie and Zhang, Hanrong and Liang, Wei and Zhang, Yuxuan and Dai, Yutong and He, Lifang and Yu, Philip S and Xu, Ran and Li, Xiang and others},
  journal={arXiv preprint arXiv:2606.06741},
  year={2026}
}

@article{yuksekgonul2025optimizing,
  title={Optimizing generative AI by backpropagating language model feedback},
  author={Yuksekgonul, Mert and Bianchi, Federico and Boen, Joseph and Liu, Sheng and Lu, Pan and Huang, Zhi and Guestrin, Carlos and Zou, James},
  journal={Nature},
  volume={639},
  number={8055},
  pages={609--616},
  year={2025},
  publisher={Nature Publishing Group UK London}
}

@inproceedings{pryzant2023automatic,
  title={Automatic prompt optimization with “gradient descent” and beam search},
  author={Pryzant, Reid and Iter, Dan and Li, Jerry and Lee, Yin and Zhu, Chenguang and Zeng, Michael},
  booktitle={Proceedings of the 2023 conference on empirical methods in natural language processing},
  pages={7957--7968},
  year={2023}
}

@article{bertsch2025oolong,
  title={Oolong: Evaluating long context reasoning and aggregation capabilities},
  author={Bertsch, Amanda and Pratapa, Adithya and Mitamura, Teruko and Neubig, Graham and Gormley, Matthew R},
  journal={arXiv preprint arXiv:2511.02817},
  year={2025}
}

@article{liu2025comprehensive,
  title={A comprehensive survey on long context language modeling},
  author={Liu, Jiaheng and Zhu, Dawei and Bai, Zhiqi and He, Yancheng and Liao, Huanxuan and Que, Haoran and Wang, Zekun and Zhang, Chenchen and Zhang, Ge and Zhang, Jiebin and others},
  journal={arXiv preprint arXiv:2503.17407},
  year={2025}
}

@inproceedings{sutskever2013importance,
  title={On the importance of initialization and momentum in deep learning},
  author={Sutskever, Ilya and Martens, James and Dahl, George and Hinton, Geoffrey},
  booktitle={International conference on machine learning},
  pages={1139--1147},
  year={2013},
  organization={pmlr}
}

@inproceedings{bai2025longbench,
  title={Longbench v2: Towards deeper understanding and reasoning on realistic long-context multitasks},
  author={Bai, Yushi and Tu, Shangqing and Zhang, Jiajie and Peng, Hao and Wang, Xiaozhi and Lv, Xin and Cao, Shulin and Xu, Jiazheng and Hou, Lei and Dong, Yuxiao and others},
  booktitle={Proceedings of the 63rd Annual Meeting of the Association for Computational Linguistics (Volume 1: Long Papers)},
  pages={3639--3664},
  year={2025}
}

@article{liu2026ministral,
  title={Ministral 3},
  author={Liu, Alexander H and Khandelwal, Kartik and Subramanian, Sandeep and Jouault, Victor and Rastogi, Abhinav and Sad{\'e}, Adrien and Jeffares, Alan and Jiang, Albert and Cahill, Alexandre and Gavaudan, Alexandre and others},
  journal={arXiv preprint arXiv:2601.08584},
  year={2026}
}

@misc{openai2025gptoss120bgptoss20bmodel,
      title={gpt-oss-120b \& gpt-oss-20b Model Card}, 
      author={OpenAI},
      year={2025},
      eprint={2508.10925},
      archivePrefix={arXiv},
      primaryClass={cs.CL},
      url={https://arxiv.org/abs/2508.10925}, 
}

@misc{gemmateam2026gemma4,
      title={Gemma 4 Technical Report}, 
      author={Gemma Team},
      year={2026},
      eprint={2607.02770},
      archivePrefix={arXiv},
      primaryClass={cs.CL},
      url={https://arxiv.org/abs/2607.02770}, 
}

@inproceedings{zhang2026agentic,
  title={Agentic context engineering: Evolving contexts for self-improving language models},
  author={Zhang, Qizheng and Hu, Changran and Upasani, Shubhangi and Ma, Boyuan and Hong, Fenglu and Kamanuru, Vamsidhar and Rainton, Jay and Wu, Chen and Ji, Mengmeng and Li, Hanchen and others},
  booktitle={International Conference on Learning Representations},
  volume={2026},
  pages={86069--86100},
  year={2026}
}

@inproceedings{chen2024longlora,
  title={Longlora: Efficient fine-tuning of long-context large language models},
  author={Chen, Yukang and Qian, Shengju and Tang, Haotian and Lai, Xin and Liu, Zhijian and Han, Song and Jia, Jiaya},
  booktitle={International Conference on Learning Representations},
  volume={2024},
  pages={8220--8238},
  year={2024}
}

@article{xiao2026decomposition,
  title={A Decomposition Perspective to Long-context Reasoning for LLMs},
  author={Xiao, Yanling and Xie, Huaibing and Zhao, Guoliang and Dou, Shihan and Wang, Shaolei and Liu, Yiting and Zheng, Nantao and Zhang, Cheng and Zhou, Pluto and Zhang, Zhisong and others},
  journal={arXiv preprint arXiv:2604.07981},
  year={2026}
}

@article{zhang2025recursive,
  title={Recursive language models},
  author={Zhang, Alex L and Kraska, Tim and Khattab, Omar},
  journal={arXiv preprint arXiv:2512.24601},
  year={2025}
}

@article{lin2024infinite,
  title={Infinite-llm: Efficient llm service for long context with distattention and distributed kvcache},
  author={Lin, Bin and Zhang, Chen and Peng, Tao and Zhao, Hanyu and Xiao, Wencong and Sun, Minmin and Liu, Anmin and Zhang, Zhipeng and Li, Lanbo and Qiu, Xiafei and others},
  journal={arXiv preprint arXiv:2401.02669},
  year={2024}
}

@inproceedings{ramnath2025systematic,
  title={A systematic survey of automatic prompt optimization techniques},
  author={Ramnath, Kiran and Zhou, Kang and Guan, Sheng and Mishra, Soumya Smruti and Qi, Xuan and Shen, Zhengyuan and Wang, Shuai and Woo, Sangmin and Jeoung, Sullam and Wang, Yawei and others},
  booktitle={Proceedings of the 2025 Conference on Empirical Methods in Natural Language Processing},
  pages={33066--33098},
  year={2025}
}

@article{cui2024introducing,
  title={Introducing mapo: Momentum-aided gradient descent prompt optimization},
  author={Cui, Anthony and Nandyalam, Pranav and Rufail, Andrew and Cheung, Ethan and Lei, Aiden and Zhu, Kevin and O'Brien, Sean},
  journal={arXiv preprint arXiv:2410.19499},
  year={2024}
}


\appendix
\section{MEMO Algorithm}
\label{appx:algo_memo}

We provide the detailed procedure of MEMO in Algorithm~\ref{alg:memo}. Specifically, in Lines 6–12, MEMO generates the rollout set $\mathcal{O}$ over a sampled batch $\mathcal{B}\subset\mathcal{D}_{\mathrm{train}}$. In Lines 14–15, MEMO performs independent reflections on the rollout results in parallel, using the current memory $\mathcal{M}$ as prior knowledge. A deduplication step is subsequently applied to remove redundant feedback and obtain the final reflection set $\mathcal{R}^{(s)}$, which is then used to update the memory. In Lines 17–24, MEMO applies the triggering function to identify stable refinement signals $\mathcal{M}_{\alpha}$ from the accumulated memory. If no memory item satisfies the triggering criterion, prompt refinement is skipped and the algorithm proceeds directly to the budget update and Pareto-based candidate selection in Lines 26–27. Otherwise, the refinement model leverages the activated memory items to generate a new candidate prompt $\mathcal{P}_{j+1}$, followed by memory inheritance and validation. Finally, the rollout budget is updated, and the prompt candidate and its associated memory are selected through Pareto-based selection to initialize the next optimization iteration.

\RestyleAlgo{ruled}
\begin{algorithm}[!btph]
\caption{Memory-Guided Error Momentum for Prompt Optimization}
\label{alg:memo}

\KwIn{
Seed prompt $\mathcal{P}_{\mathrm{seed}}$;
training dataset $\mathcal{D}_{\mathrm{train}}$;
validation dataset $\mathcal{D}_{\mathrm{valid}}$;
refinement threshold $\alpha$;
memory pruning threshold $\beta$;
LLM $f_\theta$;
rollout budget $B$
}

\KwOut{Optimized prompt $\mathcal{P}^*$}

\BlankLine
\tcp{Initialization}
Initialize rollout cost $c\leftarrow 0$, memory $\mathcal{M}_0\leftarrow\varnothing$,
optimization history $\mathcal{H}\leftarrow\varnothing$,
and current prompt $\mathcal{P}_0\leftarrow\mathcal{P}_{\mathrm{seed}}$\;
Set iteration index $j\leftarrow 0$\;

\While{$c < B$}{

    \BlankLine
    \tcp{Generate rollouts on training samples}
    Sample a batch $\mathcal{B}\subset\mathcal{D}_{\mathrm{train}}$\;
    Initialize rollout set $\mathcal{O}\leftarrow\varnothing$\;

    \ForEach{$(x_i,y_i)\in\mathcal{B}$}{
        Generate prediction:
        $\hat{y}_i=f_\theta(x_i,\mathcal{P}_j)$\;

        Compute sample-wise evaluation score:
        $s_i=\mathrm{Eval}(y_i,\hat{y}_i)$\;

        Update rollout set:
        $\mathcal{O}\leftarrow
        \mathcal{O}\cup\{(x_i,y_i,\hat{y}_i,s_i)\}$\;
    }

    \BlankLine
    \tcp{Perform parallel reflection and update memory}
    Generate sample-wise reflections $\mathcal{R}^{(s)}$
    from $\mathcal{O}$ via Eq.~\ref{eq:reflect}\;

    Update memory $\mathcal{M}_j$ using $\mathcal{R}^{(s)}$
    via Eq.~\ref{eq:update}\;

    \BlankLine
    \tcp{Trigger prompt refinement based on error frequency}
    Select activated memory items:
    $\mathcal{M}_{\alpha}
    =\{m_k\in\mathcal{M}_j\mid p_k\geq\alpha\}$\;

    \If{$\mathcal{M}_{\alpha}\neq\varnothing$}{
        Generate candidate prompt $\widetilde{\mathcal{P}}_{j+1}$
        via Eq.~\ref{eq:refine}\;

        Evaluate $\widetilde{\mathcal{P}}_{j+1}$ on
        $\mathcal{D}_{\mathrm{valid}}$ to obtain
        sample-wise scores $S_{\mathrm{valid}}$\;

        Update optimization history:
        $\mathcal{H}\leftarrow
        \mathcal{H}\cup
        \{(\widetilde{\mathcal{P}}_{j+1},S_{\mathrm{valid}})\}$\;

        Inherit and prune memory to obtain
        $\mathcal{M}_{j+1}$ via Eq.~\ref{eq:inherit}\;

        $j\leftarrow j+1$\;
    }

    \BlankLine
    \tcp{Update rollout cost and select optimization state}
    $c\leftarrow c+|\mathcal{B}|$\;

    Select the base prompt $\mathcal{P}_j$ and its associated memory
    $\mathcal{M}_j$ using Algorithm~\ref{appx:algo_pareto}\;
}

\BlankLine
\Return{$\mathcal{P}^*=\arg\max_{(\mathcal{P},S_{\mathrm{valid}})\in\mathcal{H}}\frac{1}{|S_{\mathrm{valid}}|}\sum_{s\in S_{\mathrm{valid}}} s$}
\end{algorithm}

\section{Pareto-based Candidates Selection}
\label{appx:algo_pareto}

We present the detailed procedure of the Pareto-based candidate selection used between optimization iterations in Algorithm~\ref{alg:candidate}. In Lines 3–7, we evaluate all prompt candidates generated throughout the optimization history on the validation dataset $\mathcal{D}_{\mathrm{valid}}$ and construct a sample-wise score matrix $S$, where $S_{i,j}$ denotes the evaluation score of the $j$-th prompt candidate on the $i$-th validation sample. Based on $S$, we construct the candidate set $C$ by collecting prompts that achieve the highest score on at least one validation sample. We then remove globally dominated candidates from $C$, where a candidate is considered dominated if another candidate performs at least as well on every validation sample and strictly better on at least one. Finally, in Lines 24–27, we sample the prompt candidate for the next optimization iteration with probability proportional to its number of leading validation samples. Consequently, candidates that perform well across more samples are more likely to be selected, while other non-dominated candidates retain a non-zero probability of selection. This stochastic selection mechanism preserves candidate diversity and helps prevent the optimization from prematurely converging to a local optimum.

\RestyleAlgo{ruled}
\begin{algorithm}[!btph]
\caption{Pareto-Based Candidate Selection}
\label{alg:candidate}

\KwIn{Prompt candidate set $\mathbf{P}=\{\mathcal{P}_1,\ldots,\mathcal{P}_{|\mathbf{P}|}\}$;
validation dataset $\mathcal{D}_{\mathrm{valid}}$;
task model $f_\theta$}

\KwOut{Selected prompt candidate $\mathcal{P}^*$}

\BlankLine
\tcp{Evaluate each prompt on individual validation samples}
Initialize sample-wise score matrix $S$\;

\ForEach{$(x_i,y_i)\in\mathcal{D}_{\mathrm{valid}}$}{
    \For{$j=1$ \KwTo $|\mathbf{P}|$}{
        Generate prediction:
        $\hat{y}_{i,j}=f_\theta(x_i,\mathcal{P}_j)$\;
        
        Compute sample-wise evaluation score:
        $S_{i,j}=\mathrm{Eval}(y_i,\hat{y}_{i,j})$\;
    }
}

\BlankLine
\tcp{Construct sample-wise Pareto candidate sets}
\ForEach{$(x_i,y_i)\in\mathcal{D}_{\mathrm{valid}}$}{
    $Q_i
    =
    \left\{
    \mathcal{P}_j \in \mathbf{P}
    \mid
    S_{i,j}=\max_{k} S_{i,k}
    \right\}$\;
}

Construct the initial Pareto candidate pool:
$C=\bigcup_i Q_i$\;

\BlankLine
\tcp{Remove globally dominated candidates}
Initialize the dominated candidate set $D=\varnothing$\;

\ForEach{$\mathcal{P}_j\in C$}{
    \If{$\exists\, \mathcal{P}_k \in C,\ k\neq j \text{ s.t. } S_{i,k}\geq S_{i,j},\ \forall i, \text{ and } \exists i:\ S_{i,k}>S_{i,j}$}{

    $D \leftarrow D\cup\{\mathcal{P}_j\}$\;

}
}

Update the Pareto candidate pool:
$C\leftarrow C\setminus D$\;

Update each sample-wise candidate set:
$Q_i\leftarrow Q_i\setminus D,\ \forall i$\;

\BlankLine
\tcp{Sample according to Pareto appearance frequency}
\ForEach{$\mathcal{P}_j\in C$}{
    Compute its appearance frequency:
    $
    w_j=
    \sum_i
    \mathbb{I}\!\left[\mathcal{P}_j\in Q_i\right]
    $
}

Sample $\mathcal{P}^*$ from $C$ according to
$p(\mathcal{P}^*=\mathcal{P}_j)=\frac{w_j}{\sum_{\mathcal{P}_k\in C} w_k}\;.$

\Return{$\mathcal{P}^*$}

\end{algorithm}

\section{Dataset Details}
\label{appx:dataset}

We conduct our experiments on both the synthetic and real-world splits of the Oolong benchmark~\cite{bertsch2025oolong}. Oolong is designed to evaluate long-context reasoning and information aggregation, where solving a task requires models to analyze individual pieces of information distributed throughout a long context and subsequently aggregate the derived information to produce the final answer.

\paragraph{Oolong-Synth.}
Oolong-Synth consists of naturalistic synthetic tasks constructed from existing in-context learning (ICL) datasets. Each context contains a large collection of individual instances, while the corresponding questions require the model to implicitly classify these instances and reason over the resulting labels. The tasks cover multiple forms of aggregation, including counting and distributional reasoning, reasoning over user-specific patterns, and reasoning over temporal changes in label distributions. This construction provides easily verifiable answers while requiring models to perform reasoning over information distributed throughout the context rather than retrieving a small number of relevant passages. The released dataset contains 1,300 validation and 5,200 test instances, with each context window shared across 25 questions. 

\paragraph{Oolong-Real.}
Oolong-Real extends the aggregation setting to naturally occurring conversational data. Specifically, it is constructed from transcripts of live-action Dungeons \& Dragons (D\&D) games, where models are asked to aggregate information about events and game statistics across long episode transcripts. The questions cover both single-document and multi-document settings and require operations such as counting events, reasoning about individual characters or players, computing distributions and percentages, and aggregating information across episodes. Compared with Oolong-Synth, the underlying information in Oolong-Real is embedded within free-form conversations and cannot be straightforwardly decomposed into independent labeled instances, providing a more realistic and challenging evaluation of long-context aggregation.

For both datasets, each evaluation instance is formed by concatenating the shared context window with an individual question, with the corresponding answer serving as the evaluation target. We sample 500 and 50 instances from the provided validation split for prompt optimization and validation, respectively, and use the full test split for final evaluation.

\section{MEMO pipeline Instruction Prompts}
\label{appx:prompt}

We present the instruction prompts used to guide the LLM $f_\theta$ in memory-guided reflection, prompt refinement, and feedback deduplication. Specifically, Fig.~\ref{fig:prompt_reflection_correct} and Fig.~\ref{fig:prompt_reflection_incorrect} present the reflection prompts for correct and incorrect cases, respectively. Fig.~\ref{fig:prompt_refine} presents the refinement prompt used to instruct $f_\theta$ to generate a new candidate prompt $\mathcal{P}_{j+1}$ based on the activated memory items $\mathcal{M}_{\alpha}$. Finally, Fig.~\ref{fig:dedup} presents the deduplication prompt used to merge semantically overlapping feedback generated within the same batch. The resulting deduplicated feedback is subsequently processed by the memory update function and incorporated into the memory for future optimization iterations.

\begin{figure}
\centering
\begin{promptbox}{Refining Prompt}

You are an expert prompt engineer specializing in prompt refinement. Given a prompt, a list of failure modes with evidence from failed samples, and a list of success patterns with evidence from correct samples, your task is to produce an improved version. For failure modes, revise the prompt to address them while preserving the original intent. For success patterns, selectively reinforce effective reasoning strategies where they genuinely apply. Return your results in JSON format with a "refined\_prompt" field containing the full improved prompt text and a "changes" field listing all modifications made.

\medskip

\# Prompt

\{prompt\}

\# Failure Mode List

\{failure\_list\}

\# Success Pattern List

\{success\_list\}

\end{promptbox}
\caption{Instruction prompt for refining prompt based on aggregated memory items.}
\label{fig:prompt_refine}
\end{figure}

\begin{figure}
\centering
\begin{promptbox}{Reflection Prompt - Correct Case}

You are an expert success analyst. Given a task query, a correct response, the expected true answer, and a list of existing known success patterns, your task is to:

1. Analyze how the current response succeeded — examining factors such as the overall reasoning approach, key intermediate steps, and any other effective strategies.

2. Compare the identified success patterns against the existing known success pattern list to determine if they are already covered.

3. Based on your analysis, produce the following output:
   
\ \ \ - If the success is explained by existing success patterns: return a list under "matched", each item containing the known success pattern's ID as "success\_id" and concrete evidence from this sample as "evidence".
   
\ \ \ - If this sample demonstrates new success patterns not in the known list: return a list under "new\_success\_patterns", each item containing a concise "success\_pattern" description of the approach and concrete "evidence". Limit this list to 10 items.
   
\ \ \ - If partially covered: return both "matched" and "new\_success\_patterns".

Return your results in JSON format.

\medskip

\# Task Query: 

\{query\}

\# Correct Response: 

\{response\}

\# Expected True Answer: 

\{answer\}

\# Known Success Pattern List: 

\{success\_list\}

\end{promptbox}
\caption{Instruction prompt for memory-guided reflection on correctly answered samples.}
\label{fig:prompt_reflection_correct}
\end{figure}

\begin{figure}

\centering

\begin{promptbox}{Reflection Prompt - Incorrect Case}

You are an expert error analyst specializing in failure reflection. Given a task query, a response with the wrong final result, the expected result to the query, and a list of existing known failure modes, your task is to:

1. Analyze what caused the failure in the response — examining factors such as the overall reasoning approach, intermediate-step errors, and any other potential sources of error.

2. Compare the identified failure reason against the existing known failure modes to determine if it is already covered.

3. Based on your analysis, produce the following output:
   
\ \ \ - If the failure is fully explained by known failure modes: return a list under "matched", each item containing the known failure mode's ID as "failure\_id" and concrete evidence from the current sample as "evidence".
   
\ \ \ - If the failure introduces entirely new failure modes not in the known list: return a list under "new\_failure\_modes", each item containing a concise "failure\_mode" description and concrete "evidence" from the current sample. Limit this list to 10 items.
   
\ \ \ - If the failure is partially covered: return both "matched" and "new\_failure\_modes".

Return your results in JSON format.

\medskip

\# Task Query: 

\{query\}

\# Response with the Wrong Result: 

\{response\}

\# Expected Result: 

\{answer\}

\# Known Failure Mode List: 

\{failure\_list\}

\end{promptbox}
\caption{Instruction prompt for memory-guided reflection on correctly answered samples.}
\label{fig:prompt_reflection_incorrect}
\end{figure}

\begin{figure}
\centering
\begin{promptbox}{De-duplicate Prompt}

You are an expert at identifying semantically equivalent descriptions. Given a list of items with IDs, your task is to group items that describe the same underlying concept despite differences in phrasing or wording. For each group, produce a single representative "description" and a "member\_ids" list containing the IDs that belong to the group.

Return your results in JSON format.

\bigskip

\# Item List

\{item\_list\}

\end{promptbox}
\caption{Instruction prompt to merge closely related comments within the same batch.}
\label{fig:dedup}
\end{figure}


\end{document}